\documentclass[10pt,logo,copyright]{nv}
\usepackage[square,sort&compress,comma,numbers]{natbib}
\usepackage[section]{placeins}
\usepackage{float}
\usepackage{longtable}

\newcommand{\methodname}{Narcissus}

\newif\ifhasreferences
\hasreferencestrue

\makeatletter
\newcommand{\runningtitle}[1]{\gdef\@runningtitle{#1}}
\renewcommand{\abscontent}{%
  \noindent\parbox{\linewidth}{\absfont
    \textbf{Abstract:}\nobreakspace\theabstract}%
  \@ifundefined{@keywords}{}{%
    \vskip1em\noindent\keywordsfont Keywords: \@keywords}%
}
\makeatother

\renewcommand{\titlefont}{\color{nvidiagreen}\normalfont\bfseries\fontsize{15.5}{18.5}\selectfont}
\newcommand{\reporttable}{\small
  \renewcommand{\arraystretch}{1.16}
  \setlength{\tabcolsep}{5pt}
  \arrayrulecolor{black!35}}
\newcommand{\tablehead}[1]{\textbf{#1}}
\newcommand{\tablegroup}[1]{{\color{nvidiagreen!65!black}\bfseries #1}}
\newcommand{\tablenote}[1]{\par\vspace{4pt}%
  {\raggedright\footnotesize\color{black!65}#1\par}}
\graphicspath{{figures/}{assets/}}
\hypersetup{colorlinks=true,linkcolor=nvidiagreen,citecolor=nvidiagreen,
  urlcolor=nvidiagreen,
  pdfsubject={Technical report}}

\title{\raisebox{-0.18\height}[0.92em][0pt]{\includegraphics[height=1.34em]{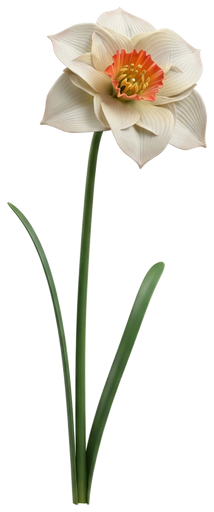}}\hspace{0.20em}Narcissus: Any-Video, Any-Robot Real-to-Sim\\
for Sim-to-Real Agent Evolution}
\runningtitle{Narcissus: Any-Video, Any-Robot Real-to-Sim for Sim-to-Real Agent Evolution}
\hypersetup{pdftitle={Narcissus: Any-Video, Any-Robot Real-to-Sim for Sim-to-Real Agent Evolution}}
\renewcommand{\today}{December 15, 2026}
\newcommand{\reportprojecturl}{https://jin-cao-tma.github.io/narcissus/}

\newcommand{\reportauthormark}[1]{\raisebox{0.55ex}{\normalfont\scriptsize #1}}
\newcommand{\reportauthorline}[1]{{\normalfont\bfseries\upshape
  \fontsize{10pt}{14pt}\selectfont #1}}
\author{%
  \makebox[\linewidth][l]{%
  \begin{minipage}{\textwidth}
  \raggedright
  \reportauthorline{Jin Cao, Wenkun He, Shixun Huang, Haonan Ge, Yunze Liu\reportauthormark{+}, Jing Wang\reportauthormark{+}}\\
  \reportauthorline{Yunong Liu, Peter Yichen Chen, Zhen Dong, Yuke Zhu, Linxi ``Jim'' Fan, Song Han, Han Cai\reportauthormark{*}}
  \par\vspace{3pt}
  {\normalfont\fontsize{10pt}{12pt}\selectfont NVIDIA\par}
  \vspace{2pt}
  {\normalfont\fontsize{8.5pt}{10.5pt}\selectfont
    \reportauthormark{+}Project Lead \quad \reportauthormark{*}Corresponding Author\par}
  \vspace{2pt}
  {\normalfont\fontsize{9pt}{11pt}\selectfont
    Blog \& Code: \href{\reportprojecturl}{\reportprojecturl}\par}
  \end{minipage}%
  }%
}
\hypersetup{pdfauthor={Jin Cao, Wenkun He, Shixun Huang, Haonan Ge, Yunze Liu, Jing Wang, Yunong Liu, Peter Yichen Chen, Zhen Dong, Yuke Zhu, Linxi "Jim" Fan, Song Han, Han Cai}}

\begin{abstract}
A visually convincing real-to-sim replay does not guarantee a controller will
survive on physical hardware. For embodied agents, a digital twin pays off when
it serves \emph{real-to-sim for sim-to-real}---letting agents practice under
realistic hardware quirks, deploy to the robot, and use real logs to refine the
twin. We present \methodname{}, an open-source framework for any-video,
any-robot real-to-sim built for sim-to-real agent evolution. From ordinary robot
video and known robot geometry (with joint or depth logs when available),
\methodname{} decouples fast physics from offline path-traced camera optics,
unifies rigid bodies with elastic plush, cables, and thin sheets in one
weld-free friction solver, and pairs a configurable hardware stress suite and
autonomous recovery with real-feedback calibration. Across diverse tabletop,
bimanual, mobile, and humanoid robots, \methodname{} builds faithful twins where
blind vision-language judges classify real and rendered frames near chance, an
unmodified $\pi_{0.5}$ policy runs zero-shot, and a harness-equipped coding
agent passes physics and visual checks that the base model fails unaided. On our
bimanual YAM workstation, failure-driven rule evolution solves full-board tile
assembly in simulation without weight updates, and calibrating once on a single
physical mosaic transfers unmodified to five unseen layouts with zero safety
halts or human resets, while zero-shot and one-shot real-to-sim baselines fail
on hardware.
\end{abstract}

\begin{document}
\maketitle
\vspace{0pt}
\begingroup
\vspace{8pt}
\setlength{\intextsep}{2pt}
\captionsetup[figure]{skip=5pt}
\begin{figure}[H]
\centering
\includegraphics[width=\linewidth]{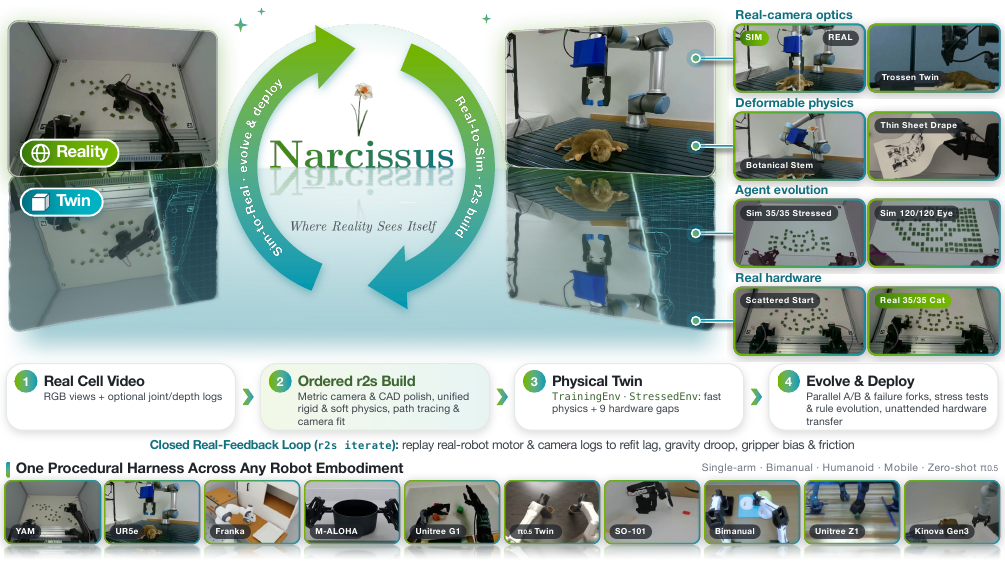}
\caption{Overview of \methodname{}. From robot video and known robot
geometry (with joint or depth logs when available), a structured harness
reconstructs metric geometry, refines rigid and deformable contacts, and
calibrates camera optics so agents evolve in simulation, deploy to hardware,
and feed physical logs back to refine the twin.}
\label{fig:overview}
\end{figure}
\endgroup

\clearpage

\begingroup
  \setcounter{tocdepth}{2}
  \setlength{\parskip}{0pt}
  \setlength{\baselineskip}{16pt}
  \hypersetup{linktoc=all}
  \pdfbookmark[1]{Contents}{contents}
  \tableofcontents
\endgroup
\clearpage

\begingroup
  \setlength{\baselineskip}{11.9pt}
  \setlength{\parskip}{3pt plus 0.5pt minus 0.5pt}
  \section{Introduction}
\label{sec:intro}

Embodied coding agents and visuomotor policies are expanding what robots can
attempt~\citep{oxe2023,zhao2023act,chi2025diffusion,kim2024openvla,octo2024,black2024pi0,pi05_2025,bjorck2025groot,liang2022code,chen2026robodojo,liu2026robotarsiunifiedharnesspretraining},
yet evolving long-horizon skills directly on physical hardware remains slow and
fragile. Physics simulators~\citep{todorov2012mujoco,newton2025} offer a fast
practice ground, but manually authoring robot, camera, and contact models for
each new workstation requires heavy specialist engineering.

Recent real-to-sim pipelines, digital-cousin generators, and neural video world
models have lowered the barrier to reconstructing visual robot scenes from
video~\citep{torne2024rialto,dai2024acdc,jiang2025phystwin,jain2025polaris,han2026re3sim,jiang2026gsworld,ranawaka2026simfoundry,lu2026seeing,chen2026agenticr2s,xu2026aha3d,gu2026real2worlds2real,liu2026robouniverse,chen2026robosimstudio,nvidia2025cosmos,gao2026dreamdojo,dou2026dreamfar,kim2026cosmospolicy,ye2026wam}.
Even so, most scene-building workflows stop at a one-shot visual twin or
trajectory export. A wide gap remains between a replay that looks
plausible on video and an executable twin where an agent can evolve controllers
and transfer them onto physical hardware.

Three practical obstacles break this real-to-sim-to-real loop. First,
\textbf{one-shot nominal twins drift from real hardware}: without refining the
twin from real execution logs, idealized simulators hide everyday physical
quirks---such as actuator lag, gravity droop, asymmetric gripper offsets,
planning stalls, and camera auto-exposure flicker---that halt controllers on
hardware. Second, \textbf{agent evolution requires fast,
deterministic physics decoupled from photorealism}: running path tracing
or pixel-space video models at every step slows parallel search and
failure-state branching, whereas skipping optical calibration leaves visual
audits ungrounded. Third, \textbf{cross-embodiment and deformable tasks remain
fragmented}: pipelines built for one workstation or rigid blocks break on
diverse embodiments, plush toys, cables, and sheets.

We introduce \methodname{}, an open-source framework for \emph{any-video,
any-robot real-to-sim for sim-to-real agent evolution}
(Figure~\ref{fig:overview}). Starting from ordinary robot footage and known
robot geometry (with joint or depth logs when available), \methodname{} pairs an
ordered workflow with a modular toolkit (Appendix~\ref{app:cli}) to construct
executable twins where agents evolve and stress-test skills in fast physics,
deploy to hardware, and feed physical episodes back to refine the twin.

\paragraph{Contributions.}
This report makes four contributions closing the real-to-sim-to-real loop:
\begin{enumerate}
  \setlength{\itemsep}{2pt}
  \setlength{\parskip}{1pt}
  \item \textbf{Any-video, any-robot reconstruction with decoupled execution.}
  One structured harness builds physical twins across diverse tabletop,
  bimanual, humanoid, and mobile robots from video, robot geometry, and logged
  motion. Agent evolution, parallel evaluation, failure branching, and stress
  rollouts run in fast physics, while path tracing and real-camera optics run
  offline (Table~\ref{tab:modes}).
  \item \textbf{Unified rigid--deformable physics and real-camera optics.}
  Building on reduced-order linear cages~\citep{huang2026prio} and open-jaw
  grasp checks~\citep{chen2026robosimstudio}, \methodname{} simulates rigid
  bodies alongside elastic plush, cables, and thin sheets in one contact solver
  with zero grasp welds and fitted real-camera optics.
  \item \textbf{Configurable hardware disturbance suite and workspace recovery.}
  We model recurring hardware reality gaps (Table~\ref{tab:hardware-gaps}) in a
  parameterized stress suite and shared guard library, paired with autonomous
  workspace recovery so controllers rehearse real quirks in simulation before
  hardware contact.
  \item \textbf{Real-feedback calibration and multi-layout physical transfer.}
  Replaying physical YAM logs refits the twin, stress suite, and offline
  preflight checks so calibrating on one mosaic layout lets the frozen
  controller transfer unmodified to unseen physical layouts. We further validate
  the framework through blind visual audits, zero-shot $\pi_{0.5}$ evaluation,
  in-simulation agent evolution, and a paired fresh-session harness ablation
  (Tables~\ref{tab:results}--\ref{tab:cold-ablation},
  Figs.~\ref{fig:real-multitask},~\ref{fig:cold-ablation}).
\end{enumerate}

  \clearpage
\endgroup

\section{Method}
\label{sec:method}

\begin{figure}[!htbp]
\centering
\includegraphics[width=\linewidth]{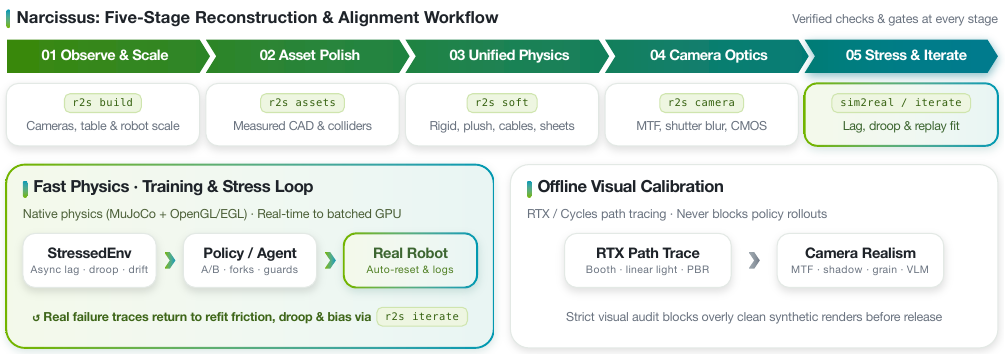}
\caption{Five-stage reconstruction workflow and decoupled execution in
\methodname{}. Four pre-rehearsal verification gates certify registration,
assets, contacts, and optics before a fifth stress-and-replay gate
(Appendix~\ref{app:checklist}). Policy rollouts, hardware stress testing, and
real-feedback replay run on fast physics, while path-traced rendering and
real-camera optical calibration run offline without slowing control.}
\label{fig:pipeline}
\end{figure}

\methodname{} treats a robot digital twin as executable, testable software
built for agent evolution and refined from real hardware
feedback~\citep{tang2024worldcoder}. Figure~\ref{fig:pipeline} illustrates the
five conceptual stages of the pipeline and its separation between fast physics
execution and offline visual calibration.

\subsection{Five-Stage Workflow and Decoupled Execution}
\label{sec:method-harness}

In our fresh-session ablation (Section~\ref{sec:results-cold-ablation}), a bare
coding agent cuts corners when building a simulator---skipping camera
calibration, attaching objects to grippers with artificial welds, or leaving
uncalibrated renders behind. \methodname{} checks for these shortcuts by
organizing scene construction into five verified stages backed by a modular
toolkit: (1)~\emph{Observe \& Scale} (camera, tabletop, and robot registration),
(2)~\emph{Asset Polish} (measured CAD and collider refinement), (3)~\emph{Unified
Physics} (rigid and deformable contact validation), (4)~\emph{Camera Optics}
(path tracing and real-camera optical matching), and (5)~\emph{Stress \& Iterate}
(hardware disturbance testing and real-feedback calibration). We refer to the
combination of (i)~a written agent playbook specifying these five stages,
(ii)~the toolkit in Table~\ref{tab:cli}, and (iii)~the automated verification
gates in Appendix~\ref{app:checklist} as the \emph{harness}; this exact package
is what our fresh-session ablation agent receives.

Reconstruction adapts to the recordings available for a workstation: ordinary
RGB video with known robot link geometry initializes camera pose, tabletop
plane, and metric scale; public dataset reconstructions pair video and robot
models with joint logs; and physical lab transfer optionally adds depth
snapshots and motor logs during twin construction while keeping deployment
perception pure RGB. Once built, the twin runs in two decoupled modes
(Table~\ref{tab:modes}). \textbf{Fast physics} runs native MuJoCo
dynamics~\citep{todorov2012mujoco} (CPU or GPU-batched) and real-time OpenGL
cameras for policy rollouts, failure branching, and stress testing.
\textbf{Offline visual calibration} runs path tracing (Blender Cycles or NVIDIA
Omniverse RTX~\citep{nvidia2026rtx}) with fitted optics on saved trajectories
to expose registration, material, and lighting errors before training and
visual audits.

\begin{table}[!htbp]
\centering
\caption{Decoupled execution modes in \methodname{}. Both modes share the same
calibrated scene and joint trajectories.}
\label{tab:modes}
\reporttable
\begin{tabularx}{\linewidth}{@{}l>{\raggedright\arraybackslash}p{3.2cm}>{\raggedright\arraybackslash}p{2.7cm}>{\raggedright\arraybackslash}X@{}}
\toprule
\tablehead{Execution Mode} & \tablehead{Backend} & \tablehead{Speed} & \tablehead{Role in Sim-to-Real Workflow}\\
\midrule
\tablegroup{Fast Physics} & MuJoCo (CPU / GPU) + OpenGL & $\approx 1\times$ per board (CPU); $49.5\times$ aggregate (GPU) & Policy training, parallel evaluation, failure branching, domain randomization, and stress testing.\\
\addlinespace[4pt]
\tablegroup{Offline Visuals} & Path tracing (Cycles / RTX) + optics & Offline (per clip) & Lighting and material fitting, background blending, real-camera optical matching, and visual audits.\\
\bottomrule
\end{tabularx}
\tablenote{Aggregate throughput of $49.5\times$ real time measured across
$1{,}024$ parallel YAM tile boards on GPU.}
\end{table}

\subsection{Metric Registration, Asset Refinement, and Unified Contact Physics}
\label{sec:method-physics}

\paragraph{Camera and robot registration.}
Given monocular or multi-view footage, the first stage extracts reference
frames, estimates 3D geometry and camera parameters using foundation vision and
segmentation models~\citep{wang2025vggt,ravi2024sam2,xu2026aha3d}, fits the
tabletop support plane, and aligns the robot model to observed link silhouettes.
When joint logs are provided, camera extrinsics and per-joint angular offsets
are jointly refined in image space, while known robot link geometry anchors
metric scale even without a depth sensor. Static backgrounds use clean
background plates and grounded shadow catchers, preserving authentic room
lighting.

\paragraph{Measured asset refinement.}
Single-view image-to-3D generators~\citep{zhao2025hunyuan3d,xiang2024trellis,chen2026sam3d}
capture organic silhouettes well, but often produce warped flat faces, wrong
metric scales, missing articulations, and rough collision hulls. Before any
object enters simulation, our mesh refinement stage authors simple fixtures
parametrically to measured dimensions, rescales reconstructed task objects onto
true support planes, fits articulated joints where needed, and generates clean
convex or primitive colliders, verifying every asset rests stably under gravity
before downstream rollouts begin.

\paragraph{Unified rigid and deformable contact physics.}
Manipulation workstations routinely combine rigid parts with compliant objects
that rigid meshes cannot approximate. Our deformable pipeline combines two
mechanisms inside one MuJoCo contact solve~\citep{todorov2012mujoco}:
(i)~following reduced-order linear deformation modeling~\citep{huang2026prio}, a
coarse volumetric cage drives an explicit photorealistic surface mesh after an
automated cage-adequacy check~\citep{huang2026prio} selects a sufficient cage
resolution; and
(ii)~following material-routed soft-body
evaluation~\citep{chen2026robosimstudio}, each object is routed to an
appropriate physical family and verified with open-jaw and friction-ablation
controls.

All three deformable families---elastic plush volumes, articulated capsule cable
chains, and inextensible thin sheets (such as paper) with bending stiffness and
aerodynamic lift and drag---execute alongside rigid bodies in our contact solver
without artificial grasp anchors. To stop agents from making objects so soft
that any grasp trivially succeeds, an automated material check enforces a
self-weight sag ceiling; objects that indent only locally at fingertips while
holding their macroscopic shape in transport stay rigid first.

\subsection{Photorealistic Rendering and Real-Camera Optical Calibration}
\label{sec:method-anticg}

Even with accurate geometry and global illumination, raw path-traced
renders~\citep{nvidia2026rtx} look noticeably synthetic beside real lab video:
edges are unnaturally crisp, shadows crush to black, brushed metal reflects too
cleanly, moving links lack motion blur, and flat walls lack sensor noise.

\begin{figure}[!htbp]
\centering
\includegraphics[width=\linewidth]{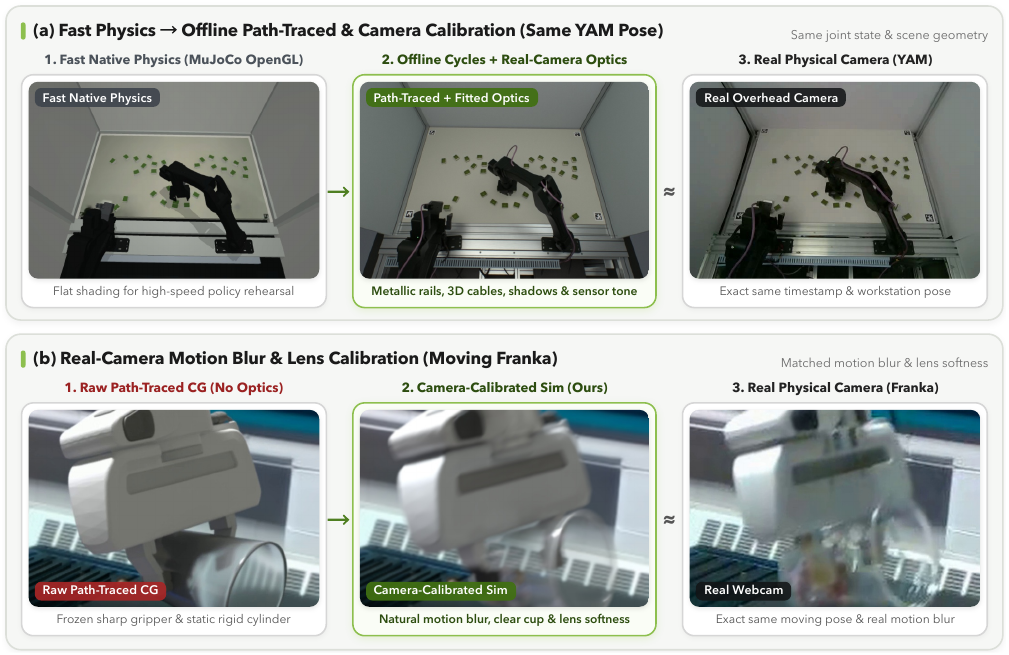}
\caption{Visual calibration from fast native physics to real-camera optics on
pose-matched frames. (a)~On the YAM workstation, refined metallic and cable
assets rendered with offline Cycles path tracing and fitted optics bridge flat
MuJoCo OpenGL renders to the real overhead camera. (b)~On a fast-moving Franka
arm, simulated motion blur and fitted lens softness align frozen raw CG with the
physical webcam.}
\label{fig:anticg}
\end{figure}

Our camera-realism calibration stage closes this visual gap
(Figure~\ref{fig:anticg}). During lighting calibration, the pipeline solves
linear room illumination against real image crops~\citep{xu2026aha3d}, enforces
realistic roughness floors on matte plastics, tables, fabrics, and brushed
metal, and keeps environment reflections active so metallic surfaces never
render flat black. Next, our optical matching module extracts a compact camera
profile directly from real footage---measuring lens blur, lifted shadow floor,
highlight glare, color dispersion, and sensor noise---and applies that finish
along with motion blur to rendered frames. Automated visual checks reject
renders that stay overly sharp, oversaturated, or show crushed shadows against
the target webcam, while checking that metallic reflections look natural,
objects stay intact, and parts clear surrounding fixtures.

\subsection{Hardware Disturbance Modeling, Runtime Guards, and Autonomous Recovery}
\label{sec:method-sim2real}

Classical domain randomization~\citep{tobin2017dr} and nominal real-to-sim
replays~\citep{torne2024rialto} often hide decisive physical failure modes until
first hardware deployment. Transfer postmortems on our bimanual tabletop workstation revealed three
recurring pitfalls: (1)~nominal twins omit dominant hardware effects such as
asymmetric per-arm gripper offsets, impulsive kicks from abrupt gripper closure,
steady-state gravity droop, servo torque cutoffs under excessive tracking error,
control-bus stalls during planning, and camera auto-exposure flicker;
(2)~separate simulation and ``real-only'' fallback scripts accumulate whenever
idealized assumptions break; and (3)~unattended multi-trial operation stalls
whenever a tipped or out-of-reach part requires human intervention.

\methodname{} addresses all three pitfalls within one configurable sim-to-real suite
that separates disturbance models from workstation-specific parameters. First, a
lightweight stress suite wraps Gym or MuJoCo environments without offline
rendering overhead, injecting recurring hardware reality gaps
(Table~\ref{tab:hardware-gaps}) without workstation-specific hardcoding.

\begin{table}[!htbp]
\centering
\caption{Nine recurring hardware reality gaps and their general runtime guards.}
\label{tab:hardware-gaps}
\reporttable
\setlength{\tabcolsep}{5pt}
\begin{tabularx}{\linewidth}{@{}>{\raggedright\arraybackslash}p{3.45cm}>{\raggedright\arraybackslash}p{4.65cm}>{\raggedright\arraybackslash}X@{}}
\toprule
\tablehead{Reality Gap} & \tablehead{Real Failure Observed} & \tablehead{General Runtime Guard}\\
\midrule
Joint transport delay & Oscillation and downward dips during lifts & Per-joint delay estimation, phase-lead damping, and paced lifting.\\
Base \& camera drift & Missed grasps and off-center placements & Local visual search prior and closed-loop placement correction.\\
Noise \& exposure flicker & False grasp misses and unstable thresholds & Bounded transient retries and reference-patch exposure locking.\\
Gravity droop & Persistent vertical error under arm load & Bringup arm-droop calibration with placement height compensation.\\
Tracking torque cutoff & Large joint jumps trigger motor shutoffs & Per-step motion capping and elevated transit waypoints.\\
Gripper bias \& short stroke & Asymmetric jaws tip parts or close with short stroke & Open-air prelift homing and per-arm jaw calibration.\\
Abrupt gripper closure & Snap-closing jaws kick rigid parts sideways & Gradual ramped closing and staged gentle release.\\
Control-bus planning stall & Long planning pauses starve motor commands & Continuous motor heartbeats maintained during planning.\\
Walls \& release kick & Arms clip corners or tilt-release flips parts & Explicit workspace keepouts and vertical damped placement.\\
\bottomrule
\end{tabularx}
\tablenote{Disturbance models and guards are parameterized without
workstation-specific code; physical validation is conducted on our bimanual YAM
workstation.}
\end{table}

Second, each disturbance class in Table~\ref{tab:hardware-gaps} pairs with a
reusable runtime guard so one unified controller executes identically in
stressed simulation and on physical hardware without real-only fallback scripts.
Third, to avoid manual resets when parts tip, drift out of reach, or leave the
two arms imbalanced, our autonomous recovery controller clears arms to inspect
occluded corners, reorients tipped parts, pulls out-of-reach parts inward along
an open lane, hands parts across arms in a shared central zone, and resets the
workspace into collision-free poses between trials.

\subsection{Closed Real-Feedback Calibration and Agent Evolution}
\label{sec:method-iterate}

Inside the fast physics loop, manipulation agents improve strategies without
updating neural network weights by running matched-seed parallel evaluations,
branching directly from saved failure states for rapid debugging while scoring
candidates strictly on full-horizon rollouts, and rehearsing controllers under
varied layouts, lighting, and physical hardware disturbances.

Before any new task touches hardware, an \textbf{offline kinematic preflight}
checks every target pose on the calibrated model without moving a motor,
rejecting poses that violate joint limits, enclosure boundaries, safe release
tilt, gripper clearance, or overhead camera visibility. Approved tasks then run
inside the hardware-stressed twin with zero task-specific tuning prior to live
deployment.

Once on the physical robot, nominal twins built purely from static images and
factory models diverge from real workstations in ways one-shot reconstruction
cannot observe beforehand. \methodname{} closes this gap through a four-step
iterative real-feedback alignment loop (Figure~\ref{fig:real-comparison}b):

\begin{enumerate}
  \setlength{\itemsep}{2pt}
  \setlength{\parskip}{1pt}
  \item \textbf{Safe bringup and actuator calibration.} Before manipulation
  starts, homing and bringup telemetry fit asymmetric per-arm gripper offsets
  and steady-state gravity droop absent from factory models.
  \item \textbf{Motor trace replay and residual attribution.} Every physical
  trial logs synchronized commanded and measured joint angles, gripper openings,
  and camera frames. Replaying real trajectories through the twin isolates
  geometric offsets, actuation residuals, and timing or sensing disturbances.
  \item \textbf{Promoting hardware findings into the twin and shared guards.}
  Depending on the residual, we update twin parameters, the shared stress suite,
  or a reusable runtime guard rather than adding workstation-specific fallback
  scripts, keeping one unified controller across simulation and reality.
  \item \textbf{Autonomous cycling and cross-layout evaluation.} Pairing
  autonomous workspace recovery with recorded-episode replay enables repeated
  alignment cycles without manual resets, while novel target layouts pass
  offline preflight and stressed simulation before deployment.
\end{enumerate}

\section{Experimental Setup}
\label{sec:setup}

\paragraph{Robot platforms and datasets.}
To test cross-embodiment reconstruction across distinct kinematic trees, we
evaluate \methodname{} across $24$ robot platforms spanning single-arm tabletop
manipulators (UR5e, UR10e, Franka Panda/FR3, Kinova Gen3, Kinova Jaco, Dobot
CR5A, Elite CS66, FANUC, Denso Cobotta, Koch, AgileX Piper, xArm6, ARX L5,
WidowX, Unitree Z1, SO-101), bimanual and humanoid stations
(ALOHA~\citep{zhao2023act}, YAM, Trossen AI, Unitree G1), and mobile
manipulators (Google Robot, PR2, Hello Robot Stretch, Mobile ALOHA), drawn from
public robotics datasets~\citep{oxe2023} and internal lab workstations. Public
reconstructions use RGB video, robot models, and joint logs with no depth
sensors; laboratory workstations optionally add depth snapshots and motor
telemetry during twin construction. End-to-end physical transfer is evaluated on
our bimanual YAM workstation.

\paragraph{Visual realism and fresh-session harness ablation.}
Alongside tabletop PSNR, we evaluate visual realism with a blind single-frame
discrimination test across eight reconstructed scenes using \textbf{GPT-6 Astra}
as judge against random chance (Table~\ref{tab:results}), and evaluate
real-camera optical calibration on pose-matched physical comparisons
(Figure~\ref{fig:anticg}). To separate our public harness from the base model,
we give two fresh \textbf{GPT-6.2 Astra} instances identical YAM inputs (video,
joint logs, and robot meshes)---one bare and one equipped with our harness---and
compare arm outline alignment, tabletop PSNR, physics and readiness checks, and
randomized blind pairwise judging by two VLM judges (\textbf{GPT-6 Luna} and
\textbf{GPT-6.2 Astra}).

\paragraph{Zero-shot policy evaluation.}
To test whether reconstructed twins support unmodified generalist policies, we
evaluate a real-world $\pi_{0.5}$ checkpoint~\citep{pi05_2025} zero-shot inside
a newly built bimanual cup-stacking twin.

\paragraph{Simulation benchmarks and physical YAM domain.}
We evaluate in-simulation agent evolution and physical transfer as two
complementary studies on the same bimanual YAM tile-assembly domain (arranging
two-sided green/white mahjong tiles green-side-up into target mosaics). In
simulation, a coding agent evolves one program to assemble the full NVIDIA Eye
board by adding rules from failure logs without weight updates, alongside a
separate friction benchmark where both arms grip rigid pencils to draw a
portrait. On physical hardware, authors and coding agents first calibrate the
twin, shared controller, runtime guards, and recovery routines on the Cat
mosaic anchor from hardware logs, then freeze the entire system. Post-freeze
evaluation runs a fresh Cat trial from a scattered board followed by five
unseen layouts (Usagi, Hatsune Miku, Chiikawa, Cinnamoroll, and Kirby) in a
single consecutive sequence with zero updates between runs, scored by
final-board target completion. All physical YAM runs perceive the workspace
from overhead and wrist RGB cameras alone (no depth at deployment; joint
telemetry stays active for control and safety).

\paragraph{Physical comparison of four deployment protocols on Cat.}
We compare four deployment protocols on the physical YAM workstation and Cat
layout---all authored offline by \textbf{GPT-6.2 Astra}, with the frozen Python
controllers executing autonomously on hardware---using RGB cameras for
perception, zero human resets, and identical external safety limits (joint step
limits, tracking-error stops, enclosure boundaries, and positive tabletop
clearance). All three calibration-free baselines receive identical nominal
inputs without prior YAM calibration logs or recovery routines:
(i)~\textbf{Zero-Shot (No Sim)}, verified offline via dry run;
(ii)~\textbf{RoboSimStudio}~\citep{chen2026robosimstudio}, run from its official
repository with only YAM I/O adapters; and
(iii)~\textbf{Real2Worlds2Real}~\citep{gu2026real2worlds2real}, run from its
official repository with the same YAM I/O adapters. Each baseline runs multiple
physical trials from scattered boards; any safety halt or startup abort ends
the trial immediately. This protocol-level comparison evaluates end-to-end
deployment workflows rather than isolating calibration alone from runtime
guards or recovery.

\section{Results}
\label{sec:results}

\begin{table}[!htbp]
\centering
\caption{Summary across visual realism, cross-embodiment twins, agent evolution,
and physical validation.}
\label{tab:results}
\reporttable
\begin{tabularx}{\linewidth}{@{}l>{\raggedright\arraybackslash}p{3.85cm}>{\raggedright\arraybackslash}p{3.35cm}>{\raggedright\arraybackslash}X@{}}
\toprule
\tablehead{Category} & \tablehead{Evaluation} & \tablehead{Headline Result} & \tablehead{Protocol Summary}\\
\midrule
\tablegroup{Visual Realism} & Blind real-vs.-sim test & $53\%$ ($51/96$; chance $50\%$) & $48$ real and $48$ rendered frames across eight scenes (static scenes use real plates).\\
 & Fresh-session harness ablation & \textbf{5/5} readiness; \textbf{7/7}$\times$2 blind & Alignment $4.5 \to 3.0\,$px, tabletop PSNR $16.4 \to 22.2\,$dB vs.\ bare agent (Table~\ref{tab:cold-ablation}).\\
\midrule
\tablegroup{Embodiments} & Cross-embodiment coverage & $24$ robot platforms & Arms, humanoids, and mobile bases; qualitative zero-shot $\pi_{0.5}$ evaluation.\\
 & Silhouette \& physics replay & $25.9 \to 1.7\,$px outline error & Friction-only pot lift on Mobile ALOHA and joint replay on YAM.\\
\midrule
\tablegroup{In-Sim Benchmarks} & Bimanual portrait drawing (sim) & $4{,}257$ strokes; $0$ drops & Friction-held pencils over $200$ drawing rounds ($66\,$m line, $91\%$ within $2\,$mm).\\
 & $120$-tile NVIDIA Eye (sim) & $51 \to 120 / 120$ tiles & Five rules from failure logs (RGB-D curve + pure-RGB sim completion); fixed weights.\\
\midrule
\tablegroup{Real Hardware} & Offline replay of real move & Missed grasp $\to 4.1\,$mm to target & Offline sim replay of $11\,$cm move (uncalibrated $110\,$mm off; repeatability $3.5\,$mm).\\
 & $35$-tile Cat comparison (real) & \textbf{1 run} ($35/35$) vs.\ $0/3$ each & Pure-RGB perception; Ours: $1$ post-freeze Cat run vs.\ $0/3$ per baseline (Table~\ref{tab:real-comparison}).\\
 & Post-freeze Cat + $5$ unseen & \textbf{35/35 + 99/99} (134/134) & Final-board target cells; calibrated on Cat, five unseen layouts with zero tuning or halts (Fig.~\ref{fig:real-multitask}).\\
\bottomrule
\end{tabularx}
\tablenote{In-simulation rows evaluate fast physics twins; the offline replay row
evaluates recorded real YAM commands in simulation, and the Cat and unseen
layout rows evaluate closed-loop execution on physical YAM.}
\end{table}

\subsection{Visual Realism and Real-Camera Optical Calibration}
\label{sec:results-visual}

Combining offline path tracing and material roughness floors with real-camera
optical calibration aligns raw CG closely with real lab footage
(Figure~\ref{fig:anticg}). On the YAM workstation, refined metallic and cable
assets rendered with Cycles and fitted optics match the overhead camera at
matched poses; on fast-moving Franka footage, simulated motion blur, lens
softness, and fitted sensor tone align renders with the physical webcam. Across
eight reconstructed scenes, a blind GPT-6 Astra judge classifies unlabeled real
and rendered single frames near random chance (Table~\ref{tab:results}).

\subsection{Cross-Embodiment Coverage and Zero-Shot Policy Evaluation}
\label{sec:results-robots}

\begin{figure}[!htbp]
\centering
\includegraphics[width=\linewidth]{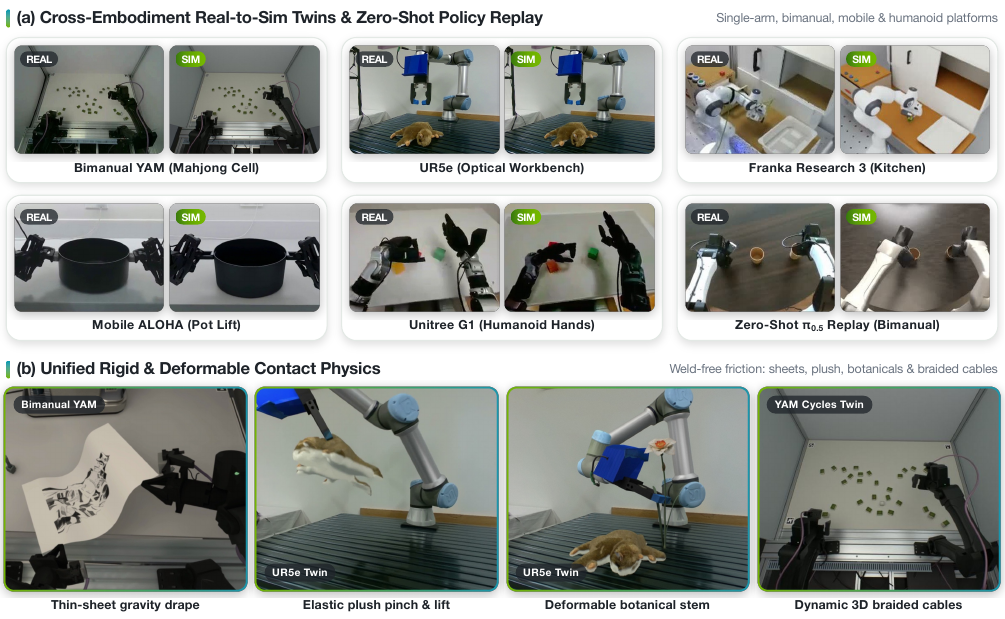}
\caption{(a)~Cross-embodiment real-to-sim twins spanning single-arm, bimanual,
mobile, and humanoid robots alongside qualitative zero-shot $\pi_{0.5}$
closed-loop evaluation. (b)~Unified rigid and deformable contact physics inside
one weld-free friction solver: bimanual thin-sheet gravity drape, elastic plush
pinch and lift, deformable botanical stem manipulation, and dynamic 3D braided
wrist cables flexing cleanly without link clipping.}
\label{fig:multirobot}
\end{figure}

Applying the same structured workflow across distinct kinematic trees builds
physical twins across tabletop, bimanual, humanoid, and mobile platforms
(Figure~\ref{fig:multirobot}a, Table~\ref{tab:results}). On public Mobile ALOHA
cabinet recordings without depth sensors, silhouette-guided registration
sharply reduces outline alignment error (Table~\ref{tab:results}), and
replaying logged motor commands lifts the cooking pot onto the cabinet shelf
through contact friction alone. On our bimanual YAM workstation, replaying real
motor trajectories through the calibrated joint controller tracks measured arm
motion across extended episodes. In a closed-loop rollout, an unmodified
real-world $\pi_{0.5}$ policy~\citep{pi05_2025} evaluated zero-shot inside a
newly built bimanual twin completes multi-cup stacking without simulation
fine-tuning, suggesting that reconstructed viewpoints, geometry, and contacts
can support direct real-to-sim policy evaluation.

\subsection{Unified Rigid and Deformable Contact Physics}
\label{sec:results-soft}

Figure~\ref{fig:multirobot}b illustrates rigid and deformable manipulation
running inside our contact solver in simulation without artificial welds. Thin
paper sheets flutter downward under aerodynamic lift and drag, settle flat
beside dropped pencils, and drape under gravity when both YAM arms lift a drawn
sheet without table interpenetration. Elastic plush volumes driven by a coarse
linear deformation cage~\citep{huang2026prio} deform between gripper pads during
UR5e lifts without collapsing or slipping, while compliant botanical stems
flex as articulated chains under fingertip friction. Dynamic 3D braided wrist cables on the YAM
twin flex across arm sweeps without link clipping. Automated self-weight sag ceilings and open-jaw drop
checks~\citep{chen2026robosimstudio} verify contact stability across UR5e, YAM,
Franka, and Trossen.

\subsection{In-Simulation Agent Evolution}
\label{sec:results-evolution}

\begin{figure}[!htbp]
\centering
\includegraphics[width=\linewidth]{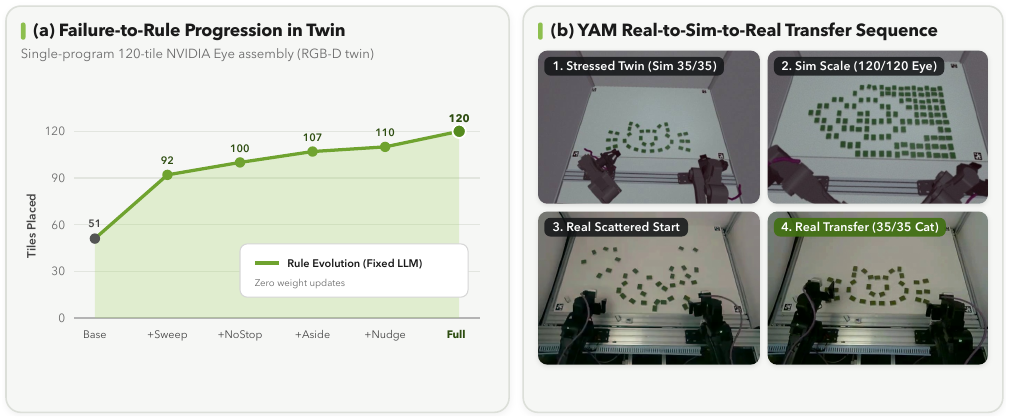}
\caption{(a)~Failure-to-rule progression on single-program $120$-tile NVIDIA
Eye assembly in our simulated RGB-D YAM twin: five general rules distilled from
failure logs lift completion to the full board with fixed model weights.
(b)~YAM rehearsal and deployment: stressed-twin Cat rehearsal, physical
scattered start, and autonomous real Cat completion alongside the separate
NVIDIA Eye simulation benchmark.}
\label{fig:evolution}
\end{figure}

Inside the fast physics loop, manipulation agents rehearse under realistic
hardware stress and distill failure-driven control rules without updating model
weights (Figure~\ref{fig:evolution}). On single-program NVIDIA Eye assembly in
a simulated RGB-D YAM twin, inspecting contact failures yields five general
rules---sweep clearance checks, avoiding premature termination, arm step-aside
coordination, edge-alignment nudging, and full-board verification---lifting
completion to the entire board with zero misplaced tiles
(Figure~\ref{fig:evolution}a, Table~\ref{tab:results}); a pure-RGB camera-only
version matching our physical workstation also completes the full board in
simulation through the same loop. Restarting from saved failure states
accelerates debugging before full-horizon evaluation.

On a separate simulation-only friction benchmark in the YAM twin, both arms grip
simulated rigid pencils purely by contact friction across closed-loop
vision-and-drawing rounds, completing a full bimanual portrait closely aligned
with the reference edges and zero pencil drops (Table~\ref{tab:results}).

\subsection{Hardware Alignment, Disturbance Analysis, and Physical Comparison}
\label{sec:results-real}

\begin{figure}[!htbp]
\centering
\includegraphics[width=\linewidth]{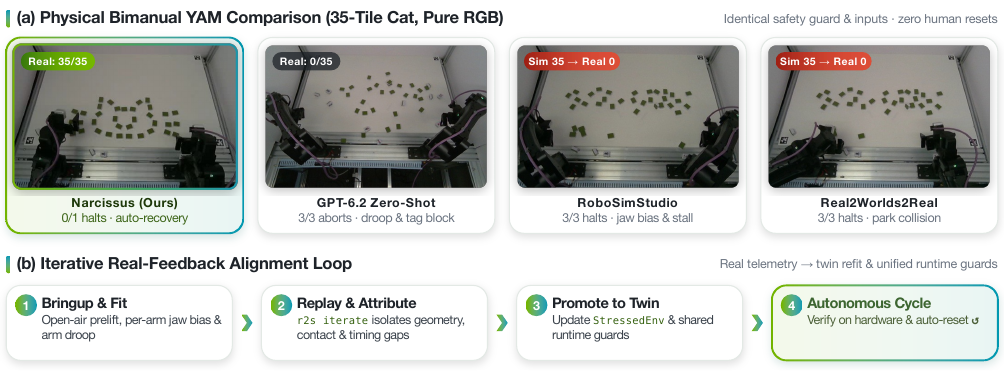}
\caption{(a)~Physical bimanual YAM comparison on the $35$-tile Cat layout
(RGB-only perception) across four deployment protocols under identical safety
limits and zero human resets: calibrated \methodname{} completes its post-freeze
run autonomously with zero halts, whereas zero-shot control aborts at startup
and nominal real-to-sim baselines that succeed in simulation trip safety halts
on hardware. (b)~Four-step iterative real-feedback alignment loop keeping the
twin, stress suite, and shared runtime guards aligned with the physical robot.}
\label{fig:real-comparison}
\end{figure}

Combining our hardware stress suite (Table~\ref{tab:hardware-gaps}), bringup
gripper-offset and gravity-droop calibration, shared runtime guards, and
autonomous recovery lets our calibrated protocol complete its post-freeze Cat
run without any of the startup aborts or safety halts seen across all baseline
trials on the same workstation. Replaying a recorded physical pick-and-place
trajectory through the twin highlights the calibration gap
(Table~\ref{tab:results}): under identical commands, the uncalibrated twin
misses the grasp completely so the tile never leaves its start, whereas
refitting the arm model from real feedback brings simulated landing close to
the arm's measured physical repeatability (Figures~\ref{fig:evolution}b
and~\ref{fig:real-comparison}a).

\begin{table}[!htbp]
\centering
\caption{Physical bimanual YAM $35$-tile Cat comparison across four end-to-end
deployment protocols (RGB cameras only, no depth, zero human resets).}
\label{tab:real-comparison}
\reporttable
\setlength{\tabcolsep}{5pt}
\begin{tabularx}{\linewidth}{@{}>{\raggedright\arraybackslash}p{3.20cm}>{\centering\arraybackslash}p{1.20cm}>{\centering\arraybackslash}p{1.40cm}>{\raggedright\arraybackslash}X@{}}
\toprule
\tablehead{Protocol} & \tablehead{Sim} & \tablehead{Cat Runs} & \tablehead{Placement Outcome \& Observed Stop}\\
\midrule
Zero-Shot (No Sim) & --- & 0 / 3 & 0 placed; startup abort (droop, occluded markers)\\
RoboSimStudio~\citep{chen2026robosimstudio} & 35 / 35 & 0 / 3 & 0 placed; safety halt (jaw offset, tracking stop)\\
Real2Worlds2Real~\citep{gu2026real2worlds2real} & 35 / 35 & 0 / 3 & 0 placed; safety halt (enclosure startup collision)\\
\midrule
\textbf{\methodname{} (Ours)} & \textbf{35 / 35} & \textbf{1 / 1} & \textbf{35/35 final board; autonomous, zero halts}\\
\bottomrule
\end{tabularx}
\tablenote{Four end-to-end deployment protocols under GPT-6.2 Astra and identical
external safety limits (does not isolate calibration alone from guards or
recovery). Baselines received identical nominal inputs ($3$ trials each, $0/9$
completed). The $1/1$ Cat entry counts the post-freeze evaluation run only
(calibration runs excluded; Cat is the calibration anchor, whereas the five
subsequent unseen layouts totaling $99/99$ final board cells are held out;
Fig.~\ref{fig:real-multitask}).}
\end{table}

\paragraph{Physical comparison of four deployment protocols on Cat.}
Table~\ref{tab:real-comparison} and Figure~\ref{fig:real-comparison}a report
outcomes across the four protocols in Section~\ref{sec:setup} under GPT-6.2
Astra and identical external safety limits. Both real-to-sim baselines solve the
Cat layout inside their own nominal twins, yet across all three
calibration-free protocols, none of the physical trials placed a single tile
before self-aborting or tripping an external safety halt:
\begin{itemize}
  \setlength{\itemsep}{2pt}
  \setlength{\parskip}{1pt}
  \item \textbf{Zero-Shot (No Sim)} passes offline dry runs yet self-aborts at
  startup on every trial due to unmodeled gravity droop exceeding its settling
  tolerance and a park posture occluding tabletop fiducial markers.
  \item \textbf{RoboSimStudio}~\citep{chen2026robosimstudio} solves Cat in its
  nominal MuJoCo twin, but in our YAM adapter integration omits per-arm gripper
  offsets and planning heartbeats, causing false jaw misses, dropped tiles, and
  tracking-error safety halts.
  \item \textbf{Real2Worlds2Real}~\citep{gu2026real2worlds2real} solves Cat
  in simulation, yet approximates robot links with coarse bounding hulls that
  miss true arm housings; in our integration, its startup motion clipped the
  enclosure corner and tripped a collision halt.
\end{itemize}
These logs highlight distinct failure points when nominal reconstruction runs
without real-feedback calibration, runtime guards, or workspace recovery.

\begin{figure}[!htbp]
\centering
\includegraphics[width=\linewidth]{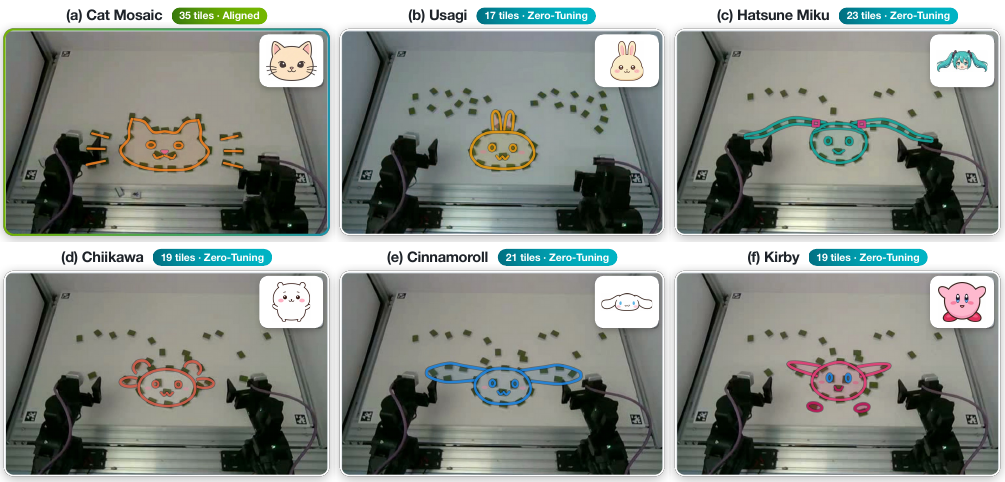}
\caption{Multi-layout physical transfer on our YAM workstation using RGB cameras
for perception (no depth at deployment), zero per-layout tuning, zero safety
halts, and zero human resets. After calibrating on the $35$-tile Cat anchor and completing a fresh post-freeze
Cat evaluation~(a), keeping the controller frozen and swapping only the target
layout completes five unseen character layouts---Usagi~(b), Hatsune Miku~(c),
Chiikawa~(d), Cinnamoroll~(e), and Kirby~(f)---by autonomously reconfiguring the
shared board from one pattern into the next.}
\label{fig:real-multitask}
\end{figure}

\paragraph{Post-calibration transfer across five unseen layouts.}
To test whether calibration overfits the Cat anchor, we froze the twin, shared
runtime guards, recovery routines, and unified controller after Cat calibration
and evaluated five unseen character layouts with distinct contours,
orientations, and reach profiles---Usagi, Hatsune Miku, Chiikawa, Cinnamoroll,
and Kirby (Figure~\ref{fig:real-multitask})---swapping only the target layout.
Offline kinematic preflight verified reachability, release tilt, gripper
clearance, and overhead camera visibility before touching hardware. Across the
post-freeze Cat run and all five unseen layouts in a consecutive sequence, every
target cell met the green-up criterion (Table~\ref{tab:results}), with surplus
tiles cleared outside each contour and zero per-layout retuning, safety halts,
or human resets. Calibrating on Cat thus enabled the frozen controller to
transfer unmodified across novel layouts on the same workstation.

\subsection{Paired Fresh-Session Ablation: Bare Agent vs.\ Open-Source Harness}
\label{sec:results-cold-ablation}

\begin{figure}[!htbp]
\centering
\includegraphics[width=\linewidth]{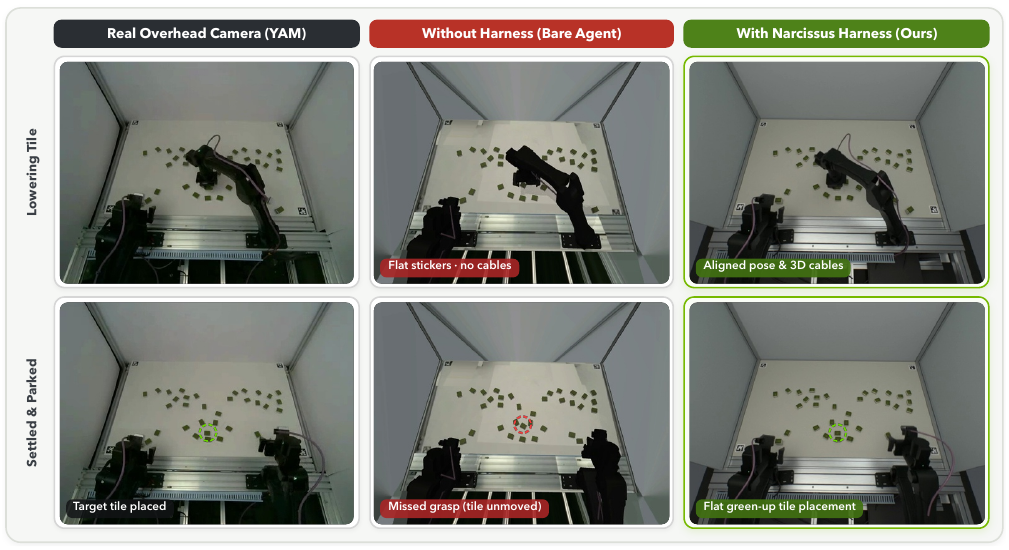}
\caption{Visual and physics replay comparison on identical YAM motor commands
using GPT-6.2 Astra. Left: real overhead camera. Middle: bare agent misses the
grasp and leaves flat stickers without cables. Right: agent with our
\methodname{} harness matches arm pose, 3D cables, and flat green-up tile
placement (Table~\ref{tab:cold-ablation}).}
\label{fig:cold-ablation}
\end{figure}

To separate our public \methodname{} harness from the base model, we gave two
fresh \textbf{GPT-6.2 Astra} instances identical YAM inputs (video, joint logs,
and robot meshes) with no prior calibration---one bare and one equipped with
our harness (Figure~\ref{fig:cold-ablation}, Table~\ref{tab:cold-ablation}).
Running bare, the agent took shortcuts that failed verification: artificial
grasp welds without finger contact, disabled gravity, non-solid walls, flat
pasted textures, and missing wrist cables. With our public harness, the fresh
agent markedly improved arm alignment and tabletop fidelity, passed contact,
gravity, and every readiness check with 3D braided cables, and was unanimously
preferred over the bare build in blind pairwise VLM judging
(Table~\ref{tab:cold-ablation}).

\begin{table}[!htbp]
\centering
\caption{Paired fresh-session ablation comparing the same coding agent
reconstructing a physical twin from identical YAM inputs without versus with our
\methodname{} harness.}
\label{tab:cold-ablation}
\reporttable
\setlength{\tabcolsep}{5pt}
\begin{tabularx}{\linewidth}{@{}>{\raggedright\arraybackslash}p{3.85cm}>{\raggedright\arraybackslash}p{5.65cm}>{\raggedright\arraybackslash}X@{}}
\toprule
\tablehead{Evaluation Criterion} & \tablehead{Bare Agent (No Harness)} & \tablehead{Agent + \methodname{} (Fresh)}\\
\midrule
Contact physics & Fail (weld shortcut, no finger contact) & \textbf{Pass (friction contact, no welds)}\\
Gravity \& stability & Fail (gravity off, unstable settle) & \textbf{Pass (full gravity, stable)}\\
Arm alignment error & 4.5\,px & \textbf{3.0\,px}\\
Tabletop fidelity (PSNR) & 16.4\,dB & \textbf{22.2\,dB}\\
Rendering \& cables & Fail (flat stickers, missing cables) & \textbf{Pass (path-traced, 3D cables)}\\
Blind pairwise preference & 0 / 7 each & \textbf{7 / 7 each (14 / 14)}\\
Readiness checks & 0 / 5 & \textbf{5 / 5}\\
\bottomrule
\end{tabularx}
\tablenote{Fresh GPT-6.2 Astra runs from identical YAM inputs (video, joint
logs, meshes; no calibration). Overhead outline alignment and tabletop crop PSNR
are harness-independent; readiness checks are harness-defined (optics, jaw bias,
droop \& torque cutoff, walls, stress). Blind preference: $7$ keyframes judged
by GPT-6 Luna ($7/7$) and GPT-6.2 Astra ($7/7$, builder backbone; $14$
judgments).}
\end{table}

\section{Related Work}
\label{sec:related}

\paragraph{Real-to-sim scene generation and digital twins.}
Automating simulation creation from real-world observations has advanced across
object reconstruction, articulation recovery, and agentic scene building. Early
real-to-sim-to-real pipelines such as RialTo~\citep{torne2024rialto}
demonstrated inverse scene reconstruction for robust manipulation, while
URDFormer~\citep{chen2024urdformer} and
Articulate-Anything~\citep{le2025articulate} automated articulated asset
modeling from RGB observations and vision-language models. Digital-cousin
methods including ACDC~\citep{dai2024acdc}, SimFoundry~\citep{ranawaka2026simfoundry},
and WorldComposer~\citep{lu2026seeing} expand a single real scene into diverse
asset and layout variations. In parallel, 3D Gaussian
Splatting~\citep{kerbl20233dgs} approaches such as
SplatSim~\citep{qureshi2025splatsim}, GSWorld~\citep{jiang2026gsworld},
Re3Sim~\citep{han2026re3sim}, and PolaRiS~\citep{jain2025polaris} improve
photorealism for RGB policy evaluation. Most closely related are recent agentic
real-to-sim frameworks, including Agentic Real2Sim~\citep{chen2026agenticr2s},
ARSTAG~\citep{li2026arstag}, AHa-3D~\citep{xu2026aha3d},
Real2Worlds2Real~\citep{gu2026real2worlds2real}, and
RoboUniverse-10K~\citep{liu2026robouniverse}, which combine foundation 3D
perception and asset generators~\citep{ravi2024sam2,wang2025vggt,zhao2025hunyuan3d,xiang2024trellis,chen2026sam3d}.
\methodname{} builds on indoor lighting and registration ideas from
AHa-3D~\citep{xu2026aha3d}, supporting cross-embodiment reconstruction and
replay, with end-to-end physical transfer demonstrated on our bimanual YAM
workstation.

\paragraph{Deformable object simulation and physical identification.}
Simulating plush toys, garments, cables, and thin sheets reliably remains a
major bottleneck in manipulation. Benchmarks such as
GarmentLab~\citep{lu2024garmentlab} and LeHome~\citep{li2026lehome} target
household deformables, while PhysTwin~\citep{jiang2025phystwin} and
Gaussian-splatting soft-body evaluation~\citep{zhang2026gssim} infer deformable
dynamics directly from video. Our deformable module builds on two recent
advances: \textbf{PRIO}~\citep{huang2026prio}, which introduces pre-trained
linear deformation spaces for reduced-order Lagrangian dynamics with closed-form
sparse-IK adequacy checks, and \textbf{RoboSimStudio}~\citep{chen2026robosimstudio},
which routes material families across specialized solvers and introduces
open-jaw and drape grasp verification. \methodname{} combines reduced-order cages and open-jaw friction controls
inside one weld-free MuJoCo solver~\citep{todorov2012mujoco}. For physical
parameter identification from real episodes, our real-feedback loop complements
inverse physics benchmarks and trackers such as IRIS~\citep{khanbayov2026iris},
GAUGE~\citep{wang2026gauge}, video parameter
inference~\citep{garcia2025learning}, and RGB-D friction
filtering~\citep{kandukuri2024physics}.

\paragraph{Video world models and visual sim-to-real transfer.}
Action-conditioned video models---including Cosmos~\citep{nvidia2025cosmos},
Cosmos Policy~\citep{kim2026cosmospolicy}, DreamDojo~\citep{gao2026dreamdojo},
DreamFAR~\citep{dou2026dreamfar}, WorldVLA~\citep{cen2025worldvla}, World
Action Models~\citep{ye2026wam}, and generative sim-to-real renderers such as
RoboRender~\citep{huang2026roborender}---synthesize realistic rollouts directly
in pixel space. Although visually compelling, pixel-space world models incur
heavy per-frame inference cost, drift over long contact-rich horizons, and do
not expose exact contact forces or deterministic state branching. By contrast,
\methodname{} produces executable physics twins~\citep{tang2024worldcoder}
backed by rigid--deformable simulation~\citep{todorov2012mujoco,newton2025} and
offline real-camera optical calibration~\citep{nvidia2026rtx} without training a
video model, pairing long-horizon fidelity with fast domain
randomization~\citep{tobin2017dr} and real-feedback recalibration (complementary
to online adaptation~\citep{sato2026dream}).

\paragraph{Data scaling, visuomotor policies, and embodied coding agents.}
Modern robotic manipulation spans end-to-end visuomotor and
vision-language-action policies~\citep{oxe2023,zhao2023act,chi2025diffusion,kim2024openvla,octo2024,black2024pi0,pi05_2025,bjorck2025groot},
automated demonstration synthesis~\citep{mandlekar2023mimicgen,jiang2025dexmimicgen,wang2023robogen,hua2024gensim2},
and coding-agent control or skill-acquisition
frameworks~\citep{liang2022code,wang2023voyager,ma2023eureka,fu2026capx,lu2026aspire,xiao2026enpire,zhu2026skillweaver,wang2026dexagent,chen2026robodojo,cleo2026,liu2026robotarsiunifiedharnesspretraining}.
\methodname{} is policy- and agent-agnostic: complementing robot-use and
robot-dev harness evolution~\citep{cleo2026,liu2026robotarsiunifiedharnesspretraining},
it provides the real-feedback-aligned simulation substrate and
unattended reset loop for both learned policies (such as $\pi_{0.5}$)
and coding agents.

\section{Conclusion and Limitations}
\label{sec:conclusion}

We presented \methodname{}, an open-source framework for any-video, any-robot
real-to-sim aimed at sim-to-real agent evolution. Separating fast physics and
hardware stress testing from offline camera optics, unifying rigid and
deformable contacts in one solver, and refitting the twin from physical logs
bridges automated reconstruction and hardware transfer. After calibrating once
on the Cat mosaic anchor, the frozen controller completes a fresh Cat run and
five unseen physical layouts with zero safety halts or human resets, whereas
calibration-free baselines fail to complete the task on hardware. A paired
fresh-session ablation further indicates that the public harness---rather than
the base model alone---drives twin fidelity and readiness.

\paragraph{Limitations.}
Automated reconstruction remains bounded by upstream tracking and depth accuracy.

\ifhasreferences
  \clearpage
  {\small\raggedright
    \setlength{\baselineskip}{10.6pt}
    \interlinepenalty=10000
    \setlength{\bibsep}{1.5pt plus 0.5pt minus 0.5pt}
    \renewcommand{\bibsection}{%
      \section*{\refname}%
      \phantomsection
      \addcontentsline{toc}{section}{\refname}}
    \bibliographystyle{unsrtnat}
    \bibliography{references/references}

@article{torne2024rialto,
  title = {{Reconciling Reality through Simulation: A Real-to-Sim-to-Real Approach for Robust Manipulation}},
  author = {Torne, Marcel and Simeonov, Anthony and Li, Zechu and Chan, April and Chen, Tao and Gupta, Abhishek and Agrawal, Pulkit},
  journal = {arXiv preprint arXiv:2403.03949},
  year = {2024}
}

@article{dai2024acdc,
  title = {{Automated Creation of Digital Cousins for Robust Policy Learning}},
  author = {Dai, Tianyuan and Wong, Josiah and Jiang, Yunfan and Wang, Chen and Gokmen, Cem and Zhang, Ruohan and Wu, Jiajun and Fei-Fei, Li},
  journal = {arXiv preprint arXiv:2410.07408},
  year = {2024}
}

@article{chen2024urdformer,
  title = {{URDFormer: A Pipeline for Constructing Articulated Simulation Environments from Real-World Images}},
  author = {Chen, Zoey and Walsman, Aaron and Memmel, Marius and Mo, Kaichun and Fang, Alex and Vemuri, Karthikeya and Wu, Alan and Fox, Dieter and Gupta, Abhishek},
  journal = {arXiv preprint arXiv:2405.11656},
  year = {2024}
}

@inproceedings{le2025articulate,
  title = {{Articulate-Anything: Automatic Modeling of Articulated Objects via a Vision-Language Foundation Model}},
  author = {Le, Long and Xie, Jason and Liang, William and Wang, Hung-Ju and Yang, Yue and Ma, Yecheng Jason and Vedder, Kyle and Krishna, Arjun and Jayaraman, Dinesh and Eaton, Eric},
  booktitle = {International Conference on Learning Representations (ICLR)},
  pages = {17578--17602},
  year = {2025}
}

@inproceedings{jiang2025phystwin,
  title = {{PhysTwin: Physics-Informed Reconstruction and Simulation of Deformable Objects from Videos}},
  author = {Jiang, Hanxiao and Hsu, Hao-Yu and Zhang, Kaifeng and Yu, Hsin-Ni and Wang, Shenlong and Li, Yunzhu},
  booktitle = {IEEE/CVF International Conference on Computer Vision (ICCV)},
  pages = {7219--7230},
  year = {2025}
}

@inproceedings{qureshi2025splatsim,
  title = {{SplatSim: Zero-Shot Sim2Real Transfer of RGB Manipulation Policies Using Gaussian Splatting}},
  author = {Qureshi, Mohammad Nomaan and Garg, Sparsh and Yandun, Francisco and Held, David and Kantor, George and Silwal, Abhisesh},
  booktitle = {IEEE International Conference on Robotics and Automation (ICRA)},
  pages = {6502--6509},
  year = {2025}
}

@inproceedings{jiang2026gsworld,
  title = {{GSWorld: Closed-Loop Photorealistic Simulation Suite for Robot Manipulation}},
  author = {Jiang, Guangqi and Chang, Haoran and Qiu, Ri-Zhao and Liang, Yutong and Ji, Mazeyu and Zhu, Jiyue and Dong, Zhao and Zou, Xueyan and Wang, Xiaolong},
  booktitle = {IEEE International Conference on Robotics and Automation (ICRA)},
  pages = {384--391},
  year = {2026}
}

@inproceedings{han2026re3sim,
  title = {{Re3Sim: Generating High-Fidelity Simulation Data via 3D-Photorealistic Real-to-Sim for Robotic Manipulation}},
  author = {Han, Xiaoshen and Yu, Junqiu and Liu, Minghuan and Chen, Yilun and Lyu, Xiaoyang and Tian, Yang and Wang, Bolun and Zhang, Weinan and Pang, Jiangmiao},
  booktitle = {IEEE International Conference on Robotics and Automation (ICRA)},
  pages = {20781--20788},
  year = {2026}
}

@article{jain2025polaris,
  title = {{PolaRiS: Scalable Real-to-Sim Evaluations for Generalist Robot Policies}},
  author = {Jain, Arhan and Zhang, Mingtong and Arora, Kanav and Chen, William and Torne, Marcel and Irshad, Muhammad Zubair and Zakharov, Sergey and Wang, Yue and Levine, Sergey and Finn, Chelsea and others},
  journal = {arXiv preprint arXiv:2512.16881},
  year = {2025}
}

@article{ranawaka2026simfoundry,
  title = {{SimFoundry: Modular and Automated Scene Generation for Policy Learning and Evaluation}},
  author = {Ranawaka, Nadun and Wong, Josiah and Pai, Wei-Lin and Chu, Wei-Teng and Dai, Tianyuan and Moghani, Masoud and Yin, Hang and Jiang, Yunfan and Durbano, Wesley and Huynh, Brandon and others},
  journal = {arXiv preprint arXiv:2606.28276},
  year = {2026}
}

@article{lu2026seeing,
  title = {{WorldComposer: Generative High-Fidelity Simulation with Digital Cousins for Generalizable Robot Learning and Evaluation}},
  author = {Lu, Jasper and Shen, Zhenhao and Wang, Yuanfei and Liu, Shugao and Xu, Shengqiang and Xie, Shawn and Xu, Jingkai and Jiang, Feng and Yang, Jade and Xie, Chen and Wu, Ruihai},
  journal = {arXiv preprint arXiv:2604.15805},
  year = {2026}
}

@article{chen2026agenticr2s,
  title = {{Agentic Real2Sim: Physics-Based World Modeling with Vision-Language Agents}},
  author = {Chen, Guanxiong and Xia, Qianjun and Peng, Jiawei and Zhang, Heng and Jing, Pengyu and Ma, Bole and Qian, Justin and Cheng, Yixian and Jiao, Ziyi and Zhou, Bingyang and others},
  journal = {arXiv preprint arXiv:2607.19190},
  year = {2026}
}

@article{li2026arstag,
  title = {{ARSTAG: An Agentic Real2Sim2Real System for Task-Specific Robot Data Generation}},
  author = {Li, Bowei and Zhang, Yuner and Liu, Changliu},
  journal = {arXiv preprint arXiv:2609.24563},
  year = {2026}
}

@article{xu2026aha3d,
  title = {{AHa-3D: 3D-Based Feedback and Refinement Loop for Agentic Real2Sim}},
  author = {Xu, Congrong and Bian, Siyuan and Gao, Jun},
  journal = {arXiv preprint arXiv:2612.15487},
  year = {2026}
}

@article{gu2026real2worlds2real,
  title = {{Real2Worlds2Real: Scaling Self-Improving Agentic Real2Sim2Real for Robot Manipulation}},
  author = {Gu, Jinzhong and Chen, Jiakai and Cao, Xinyi and Shen, Yan and Sui, Hangke and others},
  journal = {arXiv preprint arXiv:2611.31098},
  year = {2026}
}

@article{liu2026robouniverse,
  title = {{RoboUniverse-10K: Toward the Scaling Era of Agentic Robotics via Real-to-Sim Environments}},
  author = {Liu, Jinkun and Wang, Yingze and Wang, Situ and Hong, Deyao and Gao, Mingju and others},
  journal = {arXiv preprint arXiv:2611.31002},
  year = {2026}
}

@article{chen2026robosimstudio,
  title = {{RoboSimStudio: An Interactive Toolkit for Human and Agent Rapid Real2Sim of Robot Manipulation Tasks}},
  author = {Chen, Kaiyuan and Xie, Shuangyu and Yoo, Uksang and Zhu, Xinyue and Magner, Cael and others},
  journal = {arXiv preprint arXiv:2610.18835},
  year = {2026}
}

@inproceedings{zhang2026gssim,
  title = {{Real-to-Sim Robot Policy Evaluation with Gaussian Splatting Simulation of Soft-Body Interactions}},
  author = {Zhang, Kaifeng and Sha, Shuo and Jiang, Hanxiao and Loper, Matthew and Song, Hyunjong and Cai, Guangyan and Xu, Zhuo and Hu, Xiaochen and Zheng, Changxi and Li, Yunzhu},
  booktitle = {IEEE International Conference on Robotics and Automation (ICRA)},
  pages = {22356--22363},
  year = {2026}
}

@article{huang2026prio,
  title = {{PRIO: Pre-trained Representation for Interactive Objects in 4D Worlds}},
  author = {Huang, Shixun and Wei, Lifu and Chang, Yue and Geng, Chen and Zhang, Heng and others},
  journal = {arXiv preprint arXiv:2611.25500},
  year = {2026}
}

@inproceedings{todorov2012mujoco,
  title = {{MuJoCo: A Physics Engine for Model-Based Control}},
  author = {Todorov, Emanuel and Erez, Tom and Tassa, Yuval},
  booktitle = {IEEE/RSJ International Conference on Intelligent Robots and Systems (IROS)},
  pages = {5026--5033},
  year = {2012}
}

@misc{newton2025,
  title = {{Newton: GPU-Accelerated Physics Simulation for Robotics and Simulation Research}},
  author = {{Newton Contributors}},
  howpublished = {LF Projects, LLC},
  year = {2025}
}

@misc{nvidia2026rtx,
  title = {{NVIDIA Omniverse RTX Renderer}},
  author = {{NVIDIA}},
  howpublished = {Software Documentation},
  year = {2026}
}

@inproceedings{lu2024garmentlab,
  title = {{GarmentLab: A Unified Simulation and Benchmark for Garment Manipulation}},
  author = {Lu, Haoran and Wu, Ruihai and Li, Yitong and Li, Sijie and Zhu, Ziyu and Ning, Chuanruo and Shen, Yan and Luo, Longzan and Chen, Yuanpei and Dong, Hao},
  booktitle = {Advances in Neural Information Processing Systems (NeurIPS)},
  volume = {37},
  pages = {11866--11903},
  year = {2024}
}

@article{li2026lehome,
  title = {{LeHome: A Simulation Environment for Deformable Object Manipulation in Household Scenarios}},
  author = {Li, Zeyi and Yang, Yushi and Xie, Shawn and Xu, Kyle and Chen, Tianxing and Wang, Yuran and Shen, Zhenhao and Shen, Yan and Chen, Yue and Li, Wenjun and others},
  journal = {arXiv preprint arXiv:2604.22363},
  year = {2026}
}

@article{wang2026gauge,
  title = {{GAUGE: A Measurement-Grounded Benchmark for Physical Fidelity in Simulation Engines and Video World Models}},
  author = {Wang, Shuai and Feng, Yaxin and Jiang, Xuekun and Tian, Shihan and Yan, Ningyu and Shen, Xing and Lyu, Chaoyang and Wang, Hui and Zhou, Yunsong and Wang, Hanqing and others},
  journal = {arXiv preprint arXiv:2608.05948},
  year = {2026}
}

@inproceedings{khanbayov2026iris,
  title = {{IRIS: A Real-World Benchmark for Inverse Recovery and Identification of Physical Dynamic Systems from Monocular Video}},
  author = {Khanbayov, Rasul and Barhdadi, Mohamed Rayan and Serpedin, Erchin and Kurban, Hasan},
  booktitle = {European Conference on Computer Vision (ECCV)},
  pages = {366--383},
  year = {2026}
}

@inproceedings{garcia2025learning,
  title = {{Learning Physics from Video: Unsupervised Physical Parameter Estimation for Continuous Dynamical Systems}},
  author = {Garcia, Alejandro Casta{\~n}eda and Warchocki, Jan and Van Gemert, Jan and Brinks, Daan and T{\"o}men, Nergis},
  booktitle = {IEEE/CVF Conference on Computer Vision and Pattern Recognition (CVPR)},
  pages = {27924--27933},
  year = {2025}
}

@inproceedings{kandukuri2024physics,
  title = {{Physics-Based Rigid Body Object Tracking and Friction Filtering from RGB-D Videos}},
  author = {Kandukuri, Rama Krishna and Strecke, Michael and Stueckler, Joerg},
  booktitle = {International Conference on 3D Vision (3DV)},
  pages = {1259--1269},
  year = {2024}
}

@article{kerbl20233dgs,
  title = {{3D Gaussian Splatting for Real-Time Radiance Field Rendering}},
  author = {Kerbl, Bernhard and Kopanas, Georgios and Leimk{\"u}hler, Thomas and Drettakis, George},
  journal = {ACM Transactions on Graphics (TOG)},
  volume = {42},
  number = {4},
  pages = {139:1--139:14},
  year = {2023}
}

@article{ravi2024sam2,
  title = {{SAM 2: Segment Anything in Images and Videos}},
  author = {Ravi, Nikhila and Gabeur, Valentin and Hu, Yuan-Ting and Hu, Ronghang and Ryali, Chaitanya and others},
  journal = {arXiv preprint arXiv:2408.00714},
  year = {2024}
}

@inproceedings{chen2026sam3d,
  title = {{SAM 3D: 3Dfy Anything in Images}},
  author = {Chen, Xingyu and Chu, Fu-Jen and Gleize, Pierre and Liang, Kevin J. and Sax, Alexander and Tang, Hao and Wang, Weiyao and Guo, Michelle and Hardin, Thibaut and Li, Xiang and others},
  booktitle = {IEEE/CVF Conference on Computer Vision and Pattern Recognition (CVPR)},
  pages = {7220--7232},
  year = {2026}
}

@article{wang2025vggt,
  title = {{VGGT: Visual Geometry Grounded Transformer}},
  author = {Wang, Jianyuan and Chen, Minghao and Karaev, Nikita and Vedaldi, Andrea and Rupprecht, Christian and Novotny, David},
  journal = {arXiv preprint arXiv:2503.11651},
  year = {2025}
}

@article{zhao2025hunyuan3d,
  title = {{Hunyuan3D 2.0: Scaling Diffusion Models for High Resolution Textured 3D Assets Generation}},
  author = {Zhao, Zibo and Lai, Zeqiang and Lin, Qingxiang and Zhao, Yunfei and Liu, Haolin and others},
  journal = {arXiv preprint arXiv:2501.12202},
  year = {2025}
}

@article{xiang2024trellis,
  title = {{Structured 3D Latents for Scalable and Versatile 3D Generation}},
  author = {Xiang, Jianfeng and Lv, Zelong and Xu, Sicheng and Deng, Yu and Wang, Ruicheng and others},
  journal = {arXiv preprint arXiv:2412.01506},
  year = {2024}
}

@inproceedings{tobin2017dr,
  title = {{Domain Randomization for Transferring Deep Neural Networks from Simulation to the Real World}},
  author = {Tobin, Josh and Fong, Rachel and Ray, Alex and Schneider, Jonas and Zaremba, Wojciech and Abbeel, Pieter},
  booktitle = {IEEE/RSJ International Conference on Intelligent Robots and Systems (IROS)},
  pages = {23--30},
  year = {2017}
}

@article{nvidia2025cosmos,
  title = {{Cosmos World Foundation Model Platform for Physical AI}},
  author = {{NVIDIA} and Agarwal, Niket and Ali, Arslan and Bala, Maciej and others},
  journal = {arXiv preprint arXiv:2501.03575},
  year = {2025}
}

@article{kim2026cosmospolicy,
  title = {{Cosmos Policy: Fine-Tuning Video Models for Visuomotor Control and Planning}},
  author = {Kim, Moo Jin and Gao, Yihuai and Lin, Tsung-Yi and Lin, Yen-Chen and Ge, Yunhao and Lam, Grace and Liang, Percy and Song, Shuran and Liu, Ming-Yu and Finn, Chelsea and Gu, Jinwei},
  journal = {arXiv preprint arXiv:2601.16163},
  year = {2026}
}

@article{gao2026dreamdojo,
  title = {{DreamDojo: A Generalist Robot World Model from Large-Scale Human Videos}},
  author = {Gao, Shenyuan and Liang, William and Zheng, Kaiyuan and Malik, Ayaan and Ye, Seonghyeon and others},
  journal = {arXiv preprint arXiv:2602.06949},
  year = {2026}
}

@article{dou2026dreamfar,
  title = {{DreamFAR: Real-Time and Long-Horizon Interaction with Diverse Objects}},
  author = {Dou, Yiming and He, Botao and Loquercio, Antonio and Owens, Andrew and Malik, Jitendra and Sontakke, Sumedh Anand and Liu, Ruoshi},
  journal = {arXiv preprint arXiv:2611.22001},
  year = {2026}
}

@article{cen2025worldvla,
  title = {{WorldVLA: Towards Autoregressive Action World Model}},
  author = {Cen, Jun and Yu, Chaohui and Yuan, Hangjie and Jiang, Yuming and Huang, Siteng and Guo, Jiayan and Li, Xin and Song, Yibing and Luo, Hao and Wang, Fan and others},
  journal = {arXiv preprint arXiv:2506.21539},
  year = {2025}
}

@article{ye2026wam,
  title = {{World Action Models are Zero-Shot Policies}},
  author = {Ye, Seonghyeon and Ge, Yunhao and Zheng, Kaiyuan and Gao, Shenyuan and Yu, Sihyun and Kurian, George and Indupuru, Suneel and Tan, You Liang and Zhu, Chuning and Xiang, Jiannan and others},
  journal = {arXiv preprint arXiv:2602.15922},
  year = {2026}
}

@article{huang2026roborender,
  title = {{RoboRender: Robot-Oriented Video Generation for Visual Sim-to-Real Transfer}},
  author = {Huang, Huang and Ai, Wensi and Chen, Ziyu and Wang, Youhui and Du, Zijian and Liu, Yang and Yang, Jiaolong and Fei-Fei, Li and Wu, Jiajun},
  journal = {arXiv preprint arXiv:2610.09254},
  year = {2026}
}

@article{sato2026dream,
  title = {{DREAM: Deployment-Time Demonstration Generation via Real-to-Sim for Scalable Policy Adaptation}},
  author = {Sato, Makoto and Matsushima, Tatsuya and Matsuo, Yutaka and Iwasawa, Yusuke},
  journal = {arXiv preprint arXiv:2608.29078},
  year = {2026}
}

@article{oxe2023,
  title = {{Open X-Embodiment: Robotic Learning Datasets and RT-X Models}},
  author = {{Open X-Embodiment Collaboration} and O'Neill, Abby and Rehman, Abdul and Gupta, Abhinav and Maddukuri, Abhiram and others},
  journal = {arXiv preprint arXiv:2310.08864},
  year = {2023}
}

@article{zhao2023act,
  title = {{Learning Fine-Grained Bimanual Manipulation with Low-Cost Hardware}},
  author = {Zhao, Tony Z. and Kumar, Vikash and Levine, Sergey and Finn, Chelsea},
  journal = {arXiv preprint arXiv:2304.13705},
  year = {2023}
}

@article{chi2025diffusion,
  title = {{Diffusion Policy: Visuomotor Policy Learning via Action Diffusion}},
  author = {Chi, Cheng and Xu, Zhenjia and Feng, Siyuan and Cousineau, Eric and Du, Yilun and Burchfiel, Benjamin and Tedrake, Russ and Song, Shuran},
  journal = {The International Journal of Robotics Research (IJRR)},
  volume = {44},
  number = {10--11},
  pages = {1684--1704},
  year = {2025}
}

@article{kim2024openvla,
  title = {{OpenVLA: An Open-Source Vision-Language-Action Model}},
  author = {Kim, Moo Jin and Pertsch, Karl and Karamcheti, Siddharth and Xiao, Ted and Balakrishna, Ashwin and others},
  journal = {arXiv preprint arXiv:2406.09246},
  year = {2024}
}

@article{octo2024,
  title = {{Octo: An Open-Source Generalist Robot Policy}},
  author = {{Octo Model Team} and Ghosh, Dibya and Walke, Homer and Pertsch, Karl and Black, Kevin and others},
  journal = {arXiv preprint arXiv:2405.12213},
  year = {2024}
}

@article{black2024pi0,
  title = {{$\pi_0$: A Vision-Language-Action Flow Model for General Robot Control}},
  author = {Black, Kevin and Brown, Noah and Driess, Danny and Esmail, Adnan and Equi, Michael and Finn, Chelsea and others},
  journal = {arXiv preprint arXiv:2410.24164},
  year = {2024}
}

@article{pi05_2025,
  title = {{$\pi_{0.5}$: A Vision-Language-Action Model with Open-World Generalization}},
  author = {{Physical Intelligence} and Black, Kevin and Brown, Noah and Darpinian, James and Dhabalia, Karan and others},
  journal = {arXiv preprint arXiv:2504.16054},
  year = {2025}
}

@article{bjorck2025groot,
  title = {{GR00T N1: An Open Foundation Model for Generalist Humanoid Robots}},
  author = {Bjorck, Johan and Casta{\~n}eda, Fernando and Cherniadev, Nikita and Da, Xingye and Ding, Runyu and Fan, Linxi and Fang, Yu and Fox, Dieter and Hu, Fengyuan and Huang, Spencer and others},
  journal = {arXiv preprint arXiv:2503.14734},
  year = {2025}
}

@article{mandlekar2023mimicgen,
  title = {{MimicGen: A Data Generation System for Scalable Robot Learning Using Human Demonstrations}},
  author = {Mandlekar, Ajay and Nasiriany, Soroush and Wen, Bowen and Akinola, Iretiayo and Narang, Yashraj and Fan, Linxi and Zhu, Yuke and Fox, Dieter},
  journal = {arXiv preprint arXiv:2310.17596},
  year = {2023}
}

@inproceedings{jiang2025dexmimicgen,
  title = {{DexMimicGen: Automated Data Generation for Bimanual Dexterous Manipulation via Imitation Learning}},
  author = {Jiang, Zhenyu and Xie, Yuqi and Lin, Kevin and Xu, Zhenjia and Wan, Weikang and Mandlekar, Ajay and Fan, Linxi and Zhu, Yuke},
  booktitle = {IEEE International Conference on Robotics and Automation (ICRA)},
  pages = {16923--16930},
  year = {2025}
}

@article{wang2023robogen,
  title = {{RoboGen: Towards Unleashing Infinite Data for Automated Robot Learning via Generative Simulation}},
  author = {Wang, Yufei and Xian, Zhou and Chen, Feng and Wang, Tsun-Hsuan and Wang, Yian and Fragkiadaki, Katerina and Erickson, Zackory and Held, David and Gan, Chuang},
  journal = {arXiv preprint arXiv:2311.01455},
  year = {2023}
}

@article{hua2024gensim2,
  title = {{GenSim2: Scaling Robot Data Generation with Multi-Modal and Reasoning LLMs}},
  author = {Hua, Pu and Liu, Minghuan and Macaluso, Annabella and Lin, Yunfeng and Zhang, Weinan and Xu, Huazhe and Wang, Lirui},
  journal = {arXiv preprint arXiv:2410.03645},
  year = {2024}
}

@inproceedings{liang2022code,
  title = {{Code as Policies: Language Model Programs for Embodied Control}},
  author = {Liang, Jacky and Huang, Wenlong and Xia, Fei and Xu, Peng and Hausman, Karol and Ichter, Brian and Florence, Pete and Zeng, Andy},
  booktitle = {IEEE International Conference on Robotics and Automation (ICRA)},
  pages = {9493--9500},
  year = {2023}
}

@article{wang2023voyager,
  title = {{Voyager: An Open-Ended Embodied Agent with Large Language Models}},
  author = {Wang, Guanzhi and Xie, Yuqi and Jiang, Yunfan and Mandlekar, Ajay and Xiao, Chaowei and Zhu, Yuke and Fan, Linxi and Anandkumar, Anima},
  journal = {arXiv preprint arXiv:2305.16291},
  year = {2023}
}

@inproceedings{ma2023eureka,
  title = {{Eureka: Human-Level Reward Design via Coding Large Language Models}},
  author = {Ma, Yecheng Jason and Liang, William and Wang, Guanzhi and Huang, De-An and Bastani, Osbert and Jayaraman, Dinesh and Zhu, Yuke and Fan, Linxi and Anandkumar, Anima},
  booktitle = {International Conference on Learning Representations (ICLR)},
  pages = {26516--26560},
  year = {2024}
}

@inproceedings{tang2024worldcoder,
  title = {{WorldCoder, a Model-Based LLM Agent: Building World Models by Writing Code and Interacting with the Environment}},
  author = {Tang, Hao and Key, Darren and Ellis, Kevin},
  booktitle = {Advances in Neural Information Processing Systems (NeurIPS)},
  volume = {37},
  pages = {70148--70212},
  year = {2024}
}

@article{fu2026capx,
  title = {{CaP-X: A Framework for Benchmarking and Improving Coding Agents for Robot Manipulation}},
  author = {Fu, Letian and Yu, Justin and El-Refai, Karim and Kou, Ethan and Xue, Haoru and Huang, Huang and Xiao, Wenli and Wang, Guanzhi and Niu, Dantong and Li, Fei-Fei and others},
  journal = {arXiv preprint arXiv:2603.22435},
  year = {2026}
}

@article{lu2026aspire,
  title = {{ASPIRE: Agentic/Skills Discovery for Robotics}},
  author = {Lu, Runyu and Wu, Yubo and Kou, Ethan and Lin, Haotian and Fu, Letian and Xiao, Wenli and Mandlekar, Ajay and Xu, Yinzhen and Shi, Guanya and Goldberg, Ken and others},
  journal = {arXiv preprint arXiv:2607.00272},
  year = {2026}
}

@article{xiao2026enpire,
  title = {{ENPIRE: Agentic Robot Policy Self-Improvement in the Real World}},
  author = {Xiao, Wenli and Xie, Jia and Zhang, Tonghe and Lin, Haotian and Fu, Letian and Xue, Haoru and Lu, Jalen and Yang, Yi and Dai, Cunxi and Wang, Zi and others},
  journal = {arXiv preprint arXiv:2606.19980},
  year = {2026}
}

@article{zhu2026skillweaver,
  title = {{SkillWeaver: Agentic Exploration over Neural Interaction Skills for Scalable Robot Data Generation}},
  author = {Zhu, He and Zhao, Lusen and Cheng, Kwan Man and Li, Su and Fragkiadaki, Katerina},
  journal = {arXiv preprint arXiv:2609.36171},
  year = {2026}
}

@article{wang2026dexagent,
  title = {{DexAgent: An Agentic Human2Sim2Robot Framework for Dexterous Manipulation with Self-Evolving Tool Library}},
  author = {Wang, Youhui and Li, Yunzhu and Fei-Fei, Li and Wu, Jiajun and Huang, Huang},
  journal = {arXiv preprint arXiv:2609.35318},
  year = {2026}
}

@article{chen2026robodojo,
  title = {{RoboDojo: A Unified Sim-and-Real Benchmark for Comprehensive Evaluation of Generalist Robot Manipulation Policies}},
  author = {Chen, Tianxing and Chen, Yue and Li, Zixuan and Tang, Junyuan and Su, Kailun and Lu, Haoran and others},
  journal = {arXiv preprint arXiv:2607.04434},
  year = {2026}
}

@article{cleo2026,
  title = {{Cl{\'e}o: From Robot-Use To Robot-Dev Agents}},
  author = {Zhang, Junyi and Xiao, Wenli and Wang, Zihan and Ge, Jiaxin and Fu, Chuyao and Jiang, Haozhe and Zheng, Ken and Yin, Shaofeng and Li, Xiuyu and Abbeel, Pieter and Shi, Guanya and Darrell, Trevor and Kanazawa, Angjoo and Feng, Haiwen},
  journal = {arXiv preprint arXiv:2612.07934},
  year = {2026}
}

@misc{liu2026robotarsiunifiedharnesspretraining,
  title = {{Robota-RSI: Toward Unified Harness Pre-Training, Consolidation, and Post-Training for Robot-Use Agents}},
  author = {Yunze Liu and Jing Wang and Jin Cao and Haonan Ge and Wenkun He and Zhuoyang Zhang and Dantong Niu and Yunong Liu and Boyi Li and Zhen Dong and Yuke Zhu and Linxi ``Jim'' Fan and Song Han and Han Cai},
  year = {2026},
  eprint = {2612.13193},
  archivePrefix = {arXiv},
  primaryClass = {cs.RO},
  note = {arXiv preprint arXiv:2612.13193}
}
  }
\fi

\clearpage
\appendix
\section{Toolkit Overview and Verification Checklist}
\label{app:cli}

Table~\ref{tab:cli} summarizes the modular structure of \methodname{}. Core
physics simulation, soft-body validation, camera calibration, hardware stress
testing, parallel practice, and real-feedback replay run locally on CPU (with
optional GPU-batched physics); optional GPU vision and path tracing attach
externally.

\begin{table}[!htbp]
\centering
\caption{Modular toolkit structure in \methodname{}. Core physics, soft-body
checks, camera calibration, stress testing, practice, and replay run locally on
CPU; optional vision and rendering services attach externally.}
\label{tab:cli}
\reporttable
\begin{tabularx}{\linewidth}{@{}>{\raggedright\arraybackslash}p{3.45cm}>{\raggedright\arraybackslash}X@{}}
\toprule
\tablehead{Module} & \tablehead{Responsibility}\\
\midrule
\textbf{Scene builder} & Runs ordered build stages from video intake through registration, physics, and rendering.\\
\textbf{Asset refinement} & Rescales generated meshes to measured sizes, adds articulations, and builds colliders.\\
\textbf{Soft-body physics} & Builds and audits elastic volumes, cable chains, and thin sheets under pure friction.\\
\textbf{Camera optics} & Fits webcam blur, tone, glare, motion blur, and noise, and gates synthetic renders.\\
\textbf{Scene fidelity audit} & Checks material reflections, visual match, object integrity, and fixture clearances.\\
\textbf{Parallel practice} & Supports matched-seed evaluation, fast failure-state branching, and stress resets.\\
\textbf{Sim-to-real suite} & Injects hardware disturbances, runs offline kinematic preflight, and supplies guards.\\
\textbf{Real-feedback loop} & Replays physical logs against the twin to refit actuator and contact parameters.\\
\bottomrule
\end{tabularx}
\end{table}

\subsection{Stage-by-Stage Verification Gates}
\label{app:checklist}

Five stage-level verification gates certify the core properties in
Section~\ref{sec:method-harness}: four pre-rehearsal gates run before hardware
contact (agents may preview renders early), while the fifth gate governs stress
rehearsal, offline preflight, and post-deployment log replay:
\begin{enumerate}
  \setlength{\itemsep}{2pt}
  \setlength{\parskip}{1pt}
  \item \textbf{Observe \& Scale:} Verify camera alignment, tabletop plane,
  and metric scale against robot silhouettes.
  \item \textbf{Asset Polish:} Rescale generated meshes to measured dimensions,
  align support planes, add articulations, and verify gravity-stable colliders.
  \item \textbf{Unified Physics:} Verify rigid and deformable objects (elastic
  volumes, cable chains, thin sheets) under gravity and friction contact with
  zero artificial grasp welds.
  \item \textbf{Camera Optics:} Enforce realistic material roughness and room
  reflections, apply fitted camera optics and motion blur, and audit visual
  alignment, object integrity, and fixture clearances.
  \item \textbf{Stress \& Iterate:} Stress-test one unified controller across
  recurring hardware disturbances, validate unseen layouts via offline
  preflight, and replay physical logs to refine the twin.
\end{enumerate}

\end{document}